\documentclass[wcp]{jmlr}

\usepackage{amsfonts}
\usepackage{multicol}
\usepackage{array}
\newcommand{\mnp}[3]{#1\times#2\times#3}
\newcommand{\nnn}[1]{\mnp{#1}{#1}{#1}}

\usepackage{longtable}

\usepackage{booktabs}

\usepackage{lineno}

\usepackage[dvipsnames]{xcolor}

\usepackage{paralist}

\usepackage{tikz}

\makeatletter
\let\Ginclude@graphics\@org@Ginclude@graphics 
\makeatother

\jmlrvolume{353,}
\jmlryear{2026}
\jmlrworkshop{ACML 2026}

\title[Apply RL to FMM]{Applying Reinforcement Learning to Fast Matrix Multiplication via Flip Graphs}

 \author{\Name{Haoshuo Fu} \Email{hfu@futurewei.com}\\
  \Name{Masood S. Mortazavi} \Email{masood.mortazavi@futurewei.com}\\
\addr 2560 N First St, San Jose, CA 95131}

\editors{Andy Song, Bo Han and Sarah Erfani}

\begin{document}

\makeatletter
\let \@jmlrpages \@empty
\makeatother

\maketitle

\begin{abstract}
Beginning with Volker Strassen's discovery, which reduced the rank for $2 \times 2 \times 2$ matrix multiplication from $8$ to $7$, a variety of schemes have been developed and used to discover rank reductions -- some direct and some dependent on earlier reductions. 
The problem poses challenges related to the large exploration space and the plethora of symmetries involved. 
In the present work, we first review and advance a scheme for finding reductions by random walks on (term-rewriting) ``flip graphs''. 
Next, inspired by reinforcement learning ideas, we develop a model for inferring more effective tours of flip graphs. 
We train a decision transformer using successful and efficient random-walk sequences that reduce the $\mnp{2}{2}{2}$ multiplication rank from $8$ to $7$. 
We use the trained decision transformer to infer rank reductions in other small-format matrix multiplications such as $\mnp{2}{3}{3}$, $\mnp{2}{3}{4}$, and $\mnp{3}{3}{3}$. This transition proves that our model has generalization capabilities, and that our scheme can be an effective method for rank reduction in a range of formats. Furthermore, our model significantly decreases the number of steps required to arrive at reduced ranks.
\end{abstract}


\section{Introduction}
Matrix algebra has been used and studied since the mid-19th century. Given the growing importance of large matrix multiplication in many computing scenarios, its rank reduction has attracted the attention of algebraists and computer scientists alike since the 1960s. In this introduction, we present a brief overview of the problem and some existing approaches.

\subsection{Problem Description}
To formulate the rank reduction problem, for matrix multiplication $A \times B = C$, we compose the bilinear scheme as a 3D tensor $\mathcal{T}$ of shape $\mnp{d_U}{d_V}{d_W}$ and write it as $\sum_{i=1}^{R}u_i\otimes v_i\otimes w_i$, where vectors $u_i$ are of dimension $d_U = |A|$, $v_i$ of dimension $d_V = |B|$, and $w_i$ of dimension $d_W=|C|$. $R$ is defined as the rank of this scheme (one way of writing $\mathcal{T}$). Call each summand $u_i\otimes v_i\otimes w_i$ a term. 

In the naive case of $m\times n$ matrices multiplying $n\times p$ matrices, the tensor denoted by $T_{m,n,p}$ can be written as $\sum_{i=1}^{m}\sum_{j=1}^{n}\sum_{k=1}^{p}e_{ij}^*\otimes e_{jk}^*\otimes e_{ik}$ and $d_U=mn$, $d_V=np$,  $d_W=mp$. 

More generally, for any bilinear function $f\colon U\otimes V\rightarrow W$, we have a tensor $\mathcal{T}_f\in U^*\otimes V^*\otimes W$. The rank of $f$ is the minimal rank of schemes of $\mathcal{T}_f$. 

For example, consider the function $f\colon M_{m,n}\otimes M_{n,p}\rightarrow M_{m,p}\rightarrow L_{m,p}$, where $L_{m,p}$ is the vector space of lower right matrices ($(a_{ij})\in M_{m,p}$ such that $m-i\le p-j$). Finding the rank of this function might be helpful for optimizing the causal masked attention scores. 
\subsection{An Example}
As an example, 
\cite{strassen1969} first discovered a multiplication rank reduction for the matrix multiplication with $(m,n,p) = (2,2,2)$: 
%
\begin{equation*}
    \begin{pmatrix}
        a_1&a_2\\a_3&a_4
    \end{pmatrix}\cdot\begin{pmatrix}
        b_1&b_2\\b_3&b_4
    \end{pmatrix}=\begin{pmatrix}
        c_1&c_2\\c_3&c_4
    \end{pmatrix},
\end{equation*}
where the resulting matrix elements are defined as $c_1 = a_1b_1+a_2b_3 $, $c_2 = a_1b_2+a_2b_4$, $c_3 = a_3b_1+a_4b_3$, and $c_4  = a_3b_2+a_4b_4$. Computing the elements of $C$ using this defined scheme involves $8$ multiplications and $4$ additions. Strassen showed that these elements can also be computed as $c_1 = m_1 + m_4 - m_5 + m_7$, $c_2 = m_3 + m_5$, $c_3 = m_2 + m_4$, and $c_4 = m_1 - m_2 + m_3 + m_6$, where the multiplicands are given as $m_1 = ( a_1 + a_4 )( b_1 + b_4 )$, $m_2 = ( a_3 + a_4 ) b_1$, $m_3 = a_1 ( b_2 - b_4 )$, $m_4 = a_4 ( b_3 - b_1 )$, $m_5 = ( a_1 + a_2 ) b_4$, $m_6 = ( a_3 - a_1 )( b_1 + b_2 )$, $m_7 = ( a_2 - a_4 )( b_3 + b_4 )$. This scheme involves $7$ multiplications and a total of $18$ additions. It uses a ternary coefficient set $\{-1,0,1\}$ to which we also confine ourselves in this study.


\subsection{Previous Works}


\subsubsection{Finding Exponents}
Since \cite{strassen1969} first discovered rank 7 scheme for $\nnn{2}$ case, attention was drawn to techniques that would push the reduction limits on very large matrices. Strassen obtained $O(n^{\log_2 7})$ for general $\nnn{n}$ cases. 
A relevant question of interest is how fast $n\times n$ matrix multiplication can asymptotically be.

Defining order exponent $\omega$ as 
\begin{equation*}
    \omega = \inf\bigl\{e : \text{multiplying two }n\times n\text{ matrices costs }O(n^e)\bigr\}.
\end{equation*}
we summarize some of the earlier results, for large $n$, in the following table:
\begin{center}
\begin{tabular}{lll}
    \hline
    Year & Bound on $\omega$ & Authors\\
    \hline
    pre-1969 & $3$ & (naive)\\
    1969 & $\leq \log_2 7 \approx 2.807$ & \cite{strassen1969} \\
    1986 & $\leq 2.479$ & \cite{strassen1987} \\
    1990 & $\leq 2.376$ & \cite{coppersmith1987matrix} \\
    2012 & $\leq 2.3727$ & \cite{williams2012} \\
    2024 & $\leq 2.3716$ & \cite{williams2024new} \\
    \hline
\end{tabular}
\end{center}
However, these findings apply to gigantic dimensions ($>10^{100}$) with little immediate practical significance. 

\subsubsection{AlphaTensor and AlphaEvolve}
AlphaTensor \cite{fawzi2022discovering} adapts reinforcement learning methods from AlphaZero to find rank-$1$ decompositions of matrix multiplication tensors. %
At each step a deep RL agent predicts which rank-$1$ factor to add next. The agent is trained via a reward signal based on rank reduction. %
New reduction results were obtained for $(m,n,p)=(3,4,5),(4,4,5),(4,5,5)$ over $\mathbb{Z}$, and $(4,4,4),(5,5,5)$ over $\mathbb{Z}_2$. 
Subsequently, AlphaEvolve \cite{novikov2025alphaevolve} uses LLM-generated search algorithm to discover a scheme requiring only $48$ multiplications for two $4\times 4$ matrices. The initial scheme used complex coefficients. This was later refined to a rational scheme whose non-integer values are confined to $\bigl\{\tfrac{1}{2},\tfrac{1}{4},\tfrac{1}{8}\bigr\}$ in \cite{dumas2025non}. 

\subsubsection{Flip Graphs}
The Flip Graph method, to be further discussed in Section \ref{sec:rw_flip_graph}, was first proposed in \cite{kauers2023flip}. Later improvements can be found in \cite{arai2024adaptive}, \cite{moosbauer2025flip}, \cite{kauers2025exploring}. Recently, \cite{perminov2026fast} released an open-sourced C++ program implementing these strategies and found many new ranks (recorded in \cite{perminov2026meta}), even in ternary cases. 
Having started with the initial rank of $m \times n \times p$ and performing flips at each stage, \cite{perminov2026meta} uses sample-rejection when searching and identifying terms with available flips. This implementation trades off some search isotropy for performance gain.
Their earlier works with flip-graphs focus on building harnesses around random walks and do not consider any machine learning approaches. 

In contrast with \cite{perminov2026meta}, our flip-graph random walks are isotropic on pre-computed available flips at each step. This slower approach enables us to harvest and focus on the higher-quality data needed to train our proposed decision transformer model, which we will discuss in greater detail in Section~\ref{sec:ml_architecture} and Figure~\ref{fig:arch}.

\subsubsection{Trilinear Aggregation}
Furthermore, \cite{schwartz2025towards} and \cite{khoruzhii2026lita} improved trilinear aggregation method to obtain some schemes for sizes including $\nnn{28}, \nnn{44}$, improving the exponents for small sizes. However, these schemes involve rational numbers such as $\frac{1}{11}$, which on current hardware lead to additional rounding errors. 

\section{Random Walk on Flip Graphs}
\label{sec:rw_flip_graph}

A flip between two terms $a\otimes b\otimes c$ and $d\otimes e\otimes f$ is valid only if one of the equations $a=\pm d$, $b=\pm e$, $c=\pm f$ holds.  Without loss of generality, assume $c=\pm f$. 

When $c=f$, we have the following identities:
\begin{align*}
	a\otimes b+d\otimes e &= (a+d)\otimes b+d\otimes (e-b)\\
	&=(a-d)\otimes b+d\otimes (e+b)\\
	&=a\otimes (b+e)+(d-a)\otimes e\\
	&=a\otimes (b-e)+(d+a)\otimes e.
\end{align*}
The four flips expressed on the right hand side have the following relationships:
The third is obtained by swapping the tensor $x\otimes y\mapsto y\otimes x$ from the first. The forth is obtained by swapping the order of addition $x+y\mapsto y+x$ from the first. The second is obtained by applying the above two operations from the first. It is precisely the undo of the first operation. The forth is the undo of the third. 

When $c=-f$, we have the identities:
\begin{align*}
	a\otimes b-d\otimes e&=(a+d)\otimes b - d\otimes (e+b)\\
	&=(a-d)\otimes b-d\otimes (e-b)\\
	&=a\otimes (b+e)-(d+a)\otimes e\\
	&=a\otimes (b-e)-(d-a)\otimes e
\end{align*}
Similarly, these four flips have the following relationships: The third is obtained by swapping the order of the tensor from the first. The forth is obtained by swapping the order of addition from the first. The first and second (and the third and forth) are undoes of each other.  

As a result, the actions can be encoded by a tuple $(s,i,j)$, where $s\in\{0,1\}$ represents whether swap the tensors or not, $i,j\in\{0,1,\ldots,R-1\}$ represents the two terms (so order matters). Furthermore, the action $(1-s,j,i)$ is always the undo of the action $(s,i,j)$. 

When two of $(a,d), (b,e), (c,f)$ are equal or negate, the sum $a\otimes b\otimes c+d\otimes e\otimes f$ becomes one term. This is called a \textbf{reduce} flip. 

When neither of $(a,d), (b,e), (c,f)$ are equal or negate, we can still have equations such as $a\otimes b\otimes c+d\otimes e\otimes f=(a+d)\otimes b\otimes c+d\otimes (e-b)\otimes c+d\otimes e\otimes (f-c)$, which increases the rank by one. In \cite{perminov2026fast}, it is used to escape the situations of deadend or local minima. 
In the RL setting, we want to train a model to find low ranks efficiently and fast. Thus, these situations of adding new terms should be avoided, particularly in the beginning, and as such, we do not use these operations as valid actions in our environment. 


\section{RL Setting}
\label{sec:rl_setting}

In the RL setting, we need to define our notions of state, action and reward. The flip actions, discussed above, imply an action space. A synthetic return-to-go reward signal encourages exploitation. The state is modeled using graph neural network techniques.  
Our architectural choices are dictated by the difficulties related to the inherent symmetries and sparse reward feedback. As noted earlier, we confined ourselves to ternary coefficient set $\{-1,0,1\}$.
\subsection{Symmetry}
The ways of writing $\sum_{i=1}^{R}u_i\otimes v_i\otimes w_i$ have a very high symmetric group. From the symmetry of addition, different orders of these terms produce equivalent schemes for matrix multiplication. For a rank $R$ scheme, this gives a symmetric group of $S_R$ and a total of $R!$ equivalent schemes. 
One expects that if a model learns a state, it should learn equivalent states as well. To induce this, \cite{fawzi2022discovering} samples and adds some equivalent states to the training data, but this strategy for handling the additive symmetry can hardly be effective as $R$ increases. 

Our approach of using graphs resolves this symmetry completely. 

Furthermore, the rank of a 3D tensor also does not depend on the basis representing the vectors $u_i,v_i,w_i$. \cite{fawzi2022discovering} chose to add some transformations of $\mathcal{T}$ by invertible matrices to training data. The numbers of invertible (or unimodular) $n^2\times n^2$ matrices are massive. 

Our approach of using graphs resolves permutation symmetries. For more on change-of-basis analysis, see subsection~\ref{sec:cob}. 

\subsection{Sparse Rewards and High Failure Rate}
For the method of flip graphs, the reward for finding a successful reduction is very sparse. The random walk may wander a million steps without finding any reductions (e.g., in the $\mnp{4}{4}{4}$ case). Thus, the rollouts are full of zero rewards, making the value head very unstable.
Furthermore, the number of terminal states would be a huge number (e.g., there are still valid flips in rank 23 of $\mnp{3}{3}{3}$ case), so the ``distance to the goal'' is ill-defined. 
Furthermore, reward sparsity remains a known challenge for typical RL algorithms such as PPO. 

\subsection{General Architecture}
\label{sec:ml_architecture}
\begin{figure}[!htbp]
\centering
\includegraphics[width=\linewidth]{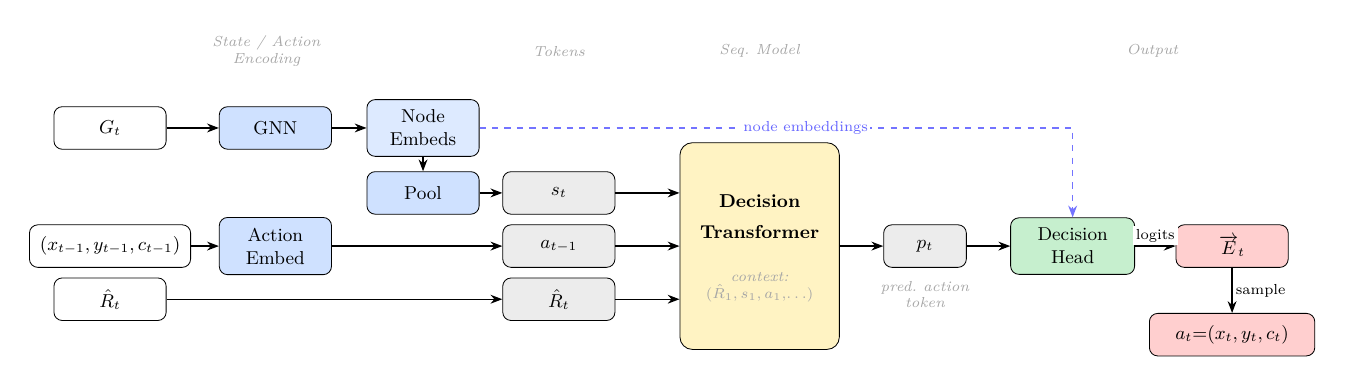}
\caption{Decision transformer training and inference for matrix multiplication rank reduction via flip graph exploration}
\label{fig:arch}
\vspace{-1cm}
\end{figure}

The general architecture of our transformer model is given in Figure~\ref{fig:arch}. The decision transformer reads a sequence of token triplets representing state, action and reward, and predicts the next action token. Our decision transformer is trained on random walk on flip-graphs for the case of $(m,n,p)=(2,2,2)$. The trained decision transformer is then used for inference on other matrix multiplication formats reported in section \ref{sec:results}.

\subsection{Offline Experience Data}
\label{sec:offline_experience_date}
Data are collected purely from random walk exploration on the flip graph for the case of  $\mnp{2}{2}{2}$ matrix multiplication.  
After any new flip action, two terms are modified. The next flip action is chosen according to the following probability scheme:
\begin{equation*}
	P(\text{choose flip } f) \;\propto\;
	\begin{cases}
		10 & \text{if } f \text{ involves a modified term,}\\
		0  & \text{if } f \text{ is an undo of the last action,}\\
		1  & \text{otherwise.}
	\end{cases}
\end{equation*}
Figure \ref{fig:result_222} shows the impact of the increased weight assigned to a flip involving a (last) modified term and the impact of avoiding the flip that undoes the last modification action.

The trajectories begin with the original rank of $8$ and end when a reduction is available, and the last flip action is the available reduction. 
Those  trajectories that end in a lower rank within $100$ steps are harvested as training data.

\subsection{Graph Representation of State}
\begin{figure}[!htbp]
\centering
    \begin{tikzpicture}[xscale=1.0,yscale=0.3]
        \node[draw, circle] (n1) at (0,6) {};
        \node[draw, circle] (n2) at (0,4) {};
        \node[draw, circle] (n3) at (0,2) {};
        \node[draw, circle] (n4) at (0,0) {};
        \node[draw, circle] (n5) at (0,-2) {};
        \node[draw, circle] (n6) at (0,-4) {};
        \node[draw, circle] (n7) at (0,-6) {};
        \node[left,font=\scriptsize] at (n1) {$m_1$};
        \node[left,font=\scriptsize] at (n2) {$m_2$};
        \node[left,font=\scriptsize] at (n3) {$m_3$};
        \node[left,font=\scriptsize] at (n4) {$m_4$};
        \node[left,font=\scriptsize] at (n5) {$m_5$};
        \node[left,font=\scriptsize] at (n6) {$m_6$};
        \node[left,font=\scriptsize] at (n7) {$m_7$};
        \node[draw, circle, blue] (u1) at (5,11) {};
        \node[draw, circle, blue] (u2) at (5,9) {};
        \node[draw, circle, blue] (u3) at (5,7) {};
        \node[draw, circle, blue] (u4) at (5,5) {};
        \node[draw, circle, purple] (v1) at (5,3) {};
        \node[draw, circle, purple] (v2) at (5,1) {};
        \node[draw, circle, purple] (v3) at (5,-1) {};
        \node[draw, circle, purple] (v4) at (5,-3) {};
        \node[draw, circle, orange] (w1) at (5,-5) {};
        \node[draw, circle, orange] (w2) at (5,-7) {};
        \node[draw, circle, orange] (w3) at (5,-9) {};
        \node[draw, circle, orange] (w4) at (5,-11) {};
        \node[right,blue,font=\scriptsize]   at (5,8)  {rows of $U$};
        \node[right,purple,font=\scriptsize] at (5,0)  {rows of $V$};
        \node[right,orange,font=\scriptsize] at (5,-8) {rows of $W$};
        \node[font=\scriptsize] at (2.5,-14) {\textcolor{red}{---} $-1$ coefficient};
        \node[font=\scriptsize] at (2.5,-15) {\textcolor{black}{---} $+1$ coefficient};
        \draw (n1.east) -- (u1.west);
        \draw (n1.east) -- (u4.west);
        \draw (n1.east) -- (v1.west);
        \draw (n1.east) -- (v4.west);
        \draw (n1.east) -- (w1.west);
        \draw (n1.east) -- (w4.west);
        \draw (n2.east) -- (u3.west);
        \draw (n2.east) -- (u4.west);
        \draw (n2.east) -- (v1.west);
        \draw (n2.east) -- (w3.west);
        \draw[red] (n2.east) -- (w4.west);
        \draw (n3.east) -- (u1.west);
        \draw (n3.east) -- (v2.west);
        \draw[red] (n3.east) -- (v4.west);
        \draw (n3.east) -- (w2.west);
        \draw (n3.east) -- (w4.west);
        \draw (n4.east) -- (u4.west);
        \draw[red] (n4.east) -- (v1.west);
        \draw (n4.east) -- (v3.west);
        \draw (n4.east) -- (w1.west);
        \draw (n4.east) -- (w3.west);
        \draw (n5.east) -- (u1.west);
        \draw (n5.east) -- (u2.west);
        \draw (n5.east) -- (v4.west);
        \draw[red] (n5.east) -- (w1.west);
        \draw (n5.east) -- (w2.west);
        \draw[red] (n6.east) -- (u1.west);
        \draw (n6.east) -- (u3.west);
        \draw (n6.east) -- (v1.west);
        \draw (n6.east) -- (v2.west);
        \draw (n6.east) -- (w4.west);
        \draw (n7.east) -- (u2.west);
        \draw[red] (n7.east) -- (u4.west);
        \draw (n7.east) -- (v3.west);
        \draw (n7.east) -- (v4.west);
        \draw (n7.east) -- (w1.west);
    \end{tikzpicture}
    \label{fig:222_basic_state_graph}
    \caption{Terminal state graph representing the Strassen reduction.}
\end{figure}
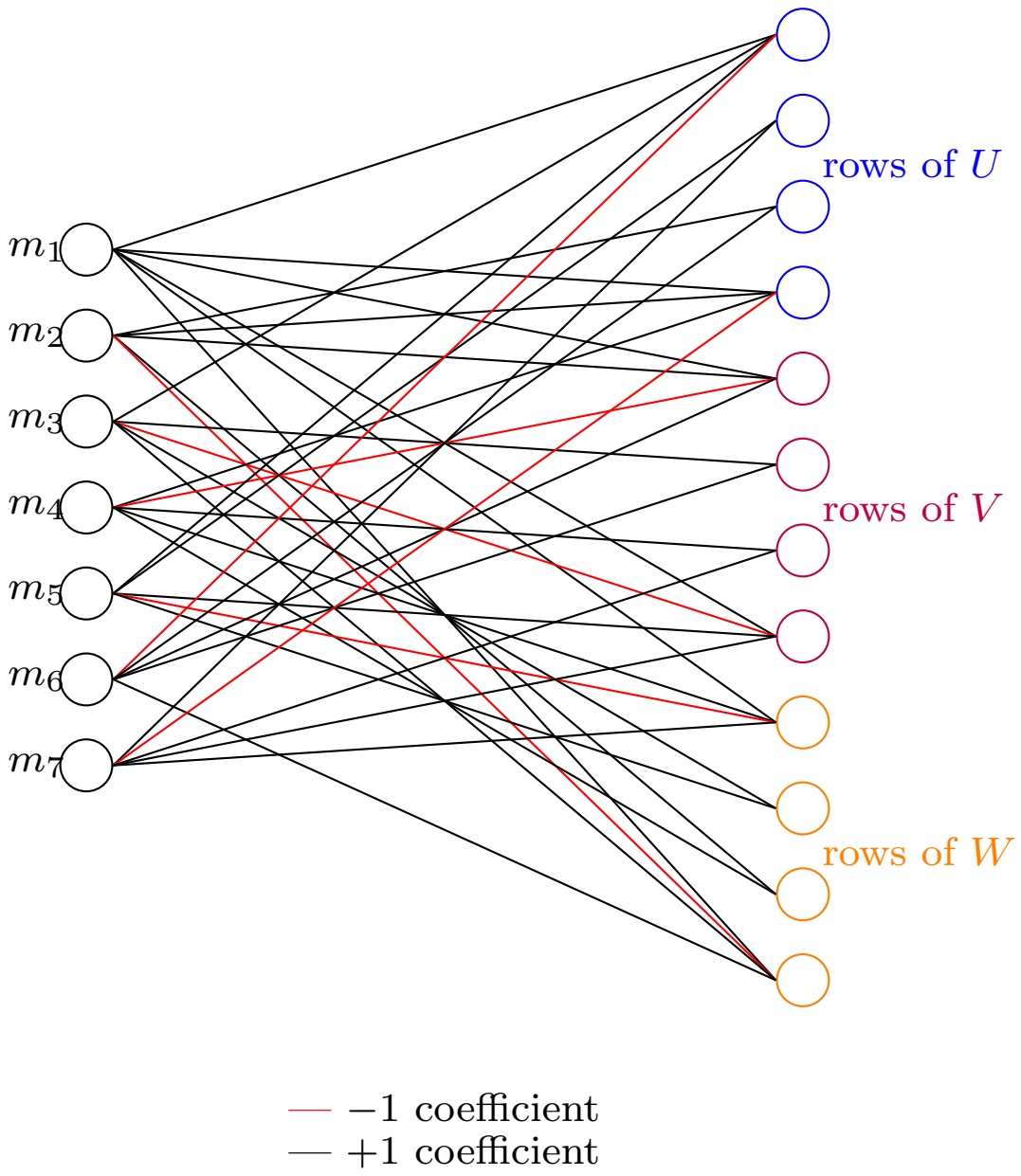

The state is encoded as a graph. There are $5$ types of nodes:
\begin{inparaenum}[(i)]
	\item term nodes, $R$ total, initially $m \times n \times p$; \item $U$ nodes, $d_U$ total;
	\item $V$ nodes, $d_V$ total;
	\item $W$ nodes, $d_W$ total;
	\item inactive nodes, none initially.
\end{inparaenum}
There are $6$ types of edges:
\begin{inparaenum}[(i)]
	\item edges that connect term nodes to feature nodes (rows of $U$, $V$, and $W$): bidirectional, $\pm 1$. $2\times 2$ types; 
	\item edges that connect term nodes to term nodes: of two types for the two different types of actions.
\end{inparaenum}

Nodes are embedded using Relational Graph Convolution Network \cite{schlichtkrull2018modeling}. To prepare the state embedding for the Decision Transformer model, we use Perceiver-style latent pooling \cite{jaegle2022perceiver}.

\subsection{Decision Transformer}
The Decision Transformer \cite{chen2021decision} uses transformer model to predict the sequence
\begin{equation*}(\widehat{R}_0,s_0,a_0,\widehat{R}_1,s_1,a_1,\ldots,\widehat{R}_n,s_n,a_n).
\end{equation*}
The model is trained by supervised learning (cross-entropy or MSE) on these trajectories.
The returns-to-go is defined by $\widehat{R}_i=\gamma^{T-i}$, where $\gamma=0.999$ and $T$ is the total length of the trajectory. 

The returns-to-go (RTG) conditions the model to seek desired future return, distinguishing Decision Transformer from pure behaviour cloning: the model is kept informed of its cumulative progress toward a rank reduction. 
As the rank $7$ cases for $\mnp{2}{2}{2}$ do not have remaining valid flips, the RTG is never $0$. At inference, the RTG is set to a constant high number to persuade the model to use its best effort, thus resolving the difficulties of different total rewards and different max steps. 

Following the original idea in \cite{chen2021decision}, the difference between the true $a_i$ and the predicted $\widehat{a}_i$ is measured as the loss function. 
As all the valid actions are included in the state, the predicted actions are masked to avoid invalid actions. Besides, a no-undo mask is also added to the model to avoid single-step undoes. 

The transformer uses RoPE (Rotary Position Embedding) to support relational positional embedding and sliding-window KV-Cache to save computations. 
\subsection{Action Encoder and Decoder}
For any action $(s,i,j)$, the action token is a linear transformation of $(s,V_i,V_j)$, where $V_i$ and $V_j$ are the node embeddings of $i$ and $j$, respectively. 

For the decoder, we use another linear transformation of $(s,V_i,V_j)$ for every valid actions $(s,i,j)$, and then compare it with the predicted action token from the decision transformer to get the logits. 
\subsection{Choosing Checkpoints}
\begin{figure}[!htbp]
    \centering
    \includegraphics[height=2in]{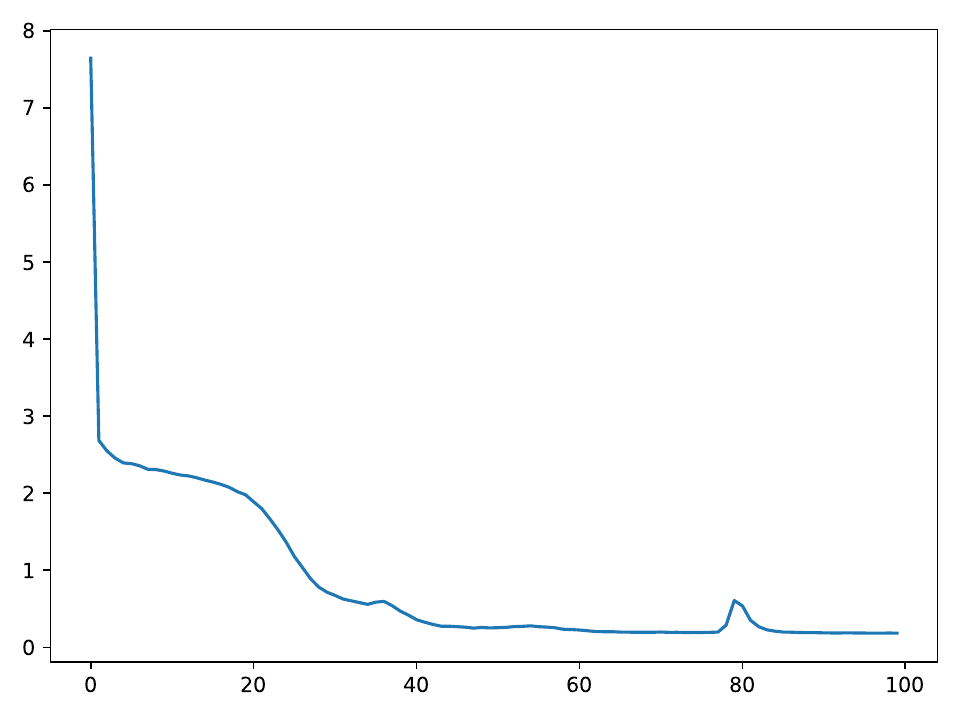}
    \caption{Loss function}
    \label{fig:loss}
\end{figure}

The training data consists of $513$ trajectories. The training uses AdamW optimizer with learning rate $10^{-4}$. With batch size $=8$, the loss of each epochs is depicted in Figure \ref{fig:loss}. 
The training runs for multiple seeds, and we evaluated checkpoints in the epochs ranging between 44 and 70 to select a best one. The evaluation runs 5000 steps in the $\mnp{2}{3}{3}$ case, and the metric is the averaged rank and the AUC of step-rank curve.

\section{Results and Ablations}
\label{sec:results}


\subsection{Data Quality}\label{sec:non-model}
It is worth noting that the data collected (for the $T_{2,2,2}$) differs from pure random in the three aspects discussed in Section \ref{sec:offline_experience_date}. We test the effect of these choices in the $\nnn{2}$ case as well as in other cases. 

\begin{figure}[!htbp]
\centering
\includegraphics[height=2in]{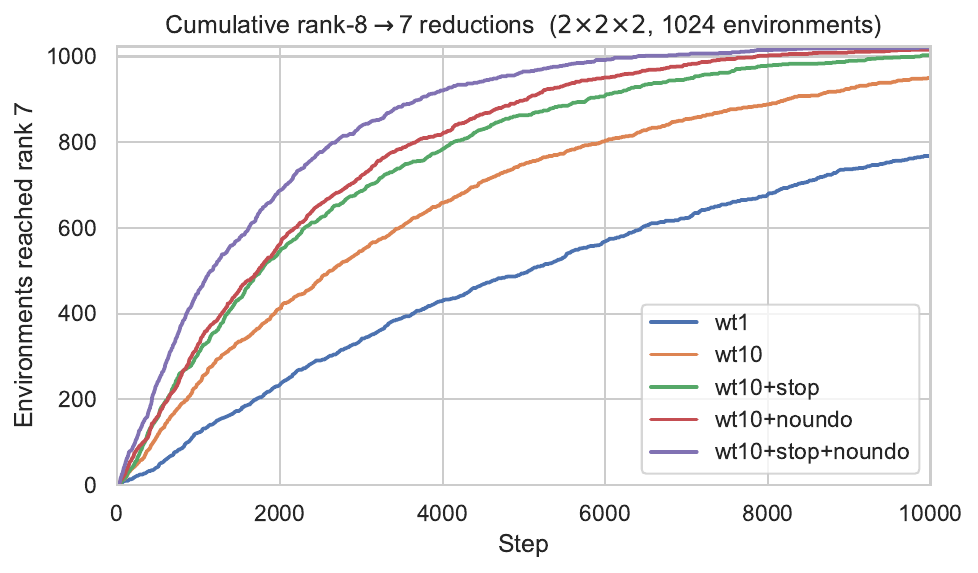}
\caption{Impact of various improvements on flip-graph random walks to discover lower ranks for the $(m,n,p) = (2,2,2)$ case; ``\textbf{stop}'' signifies greedy reduction when one is available; ``\textbf{noundo}'' signifies masking the undoing of a flip, which is itself an available flip in the successor step.}
\label{fig:result_222}
    \vspace{-1cm}
\end{figure}

Figure \ref{fig:result_222} shows that arriving at reductions can be accelerated by each of our three biases: 
\begin{inparaenum}[(i)]
\item greater weight given to flips involving most recently modified terms (``wt10'');
\item greedy execution of a reduction as soon as it becomes available (``stop''); 
\item not undoing the most recent changes (``noundo'').
\end{inparaenum}
%

\subsection{Results}
\begin{figure}[!htbp]
\centering
\includegraphics[width=1.0\linewidth]{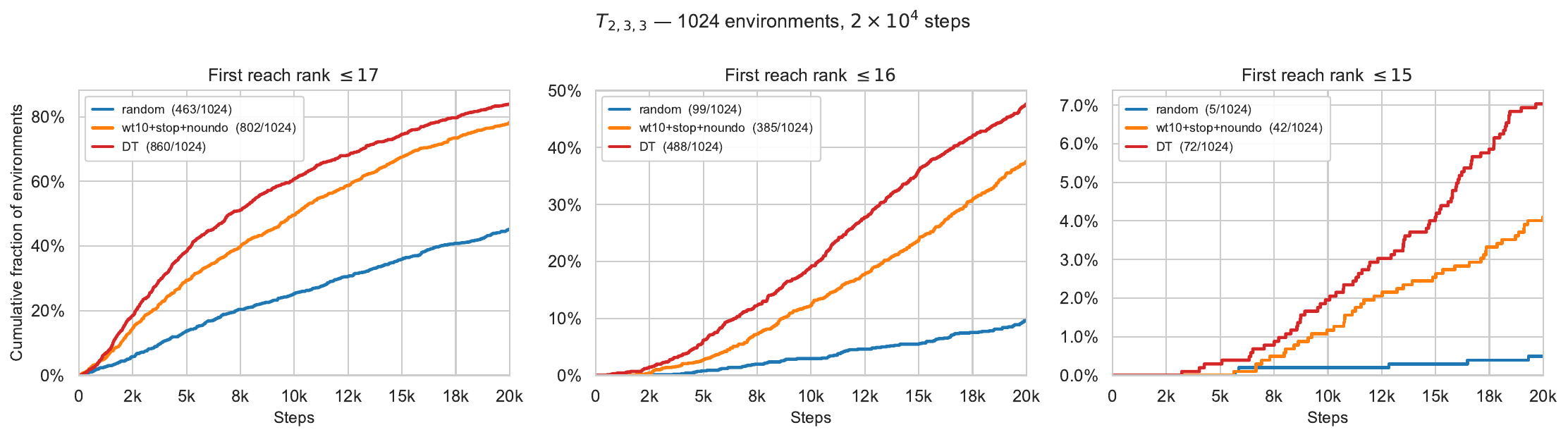}
\includegraphics[width=1.0\linewidth]{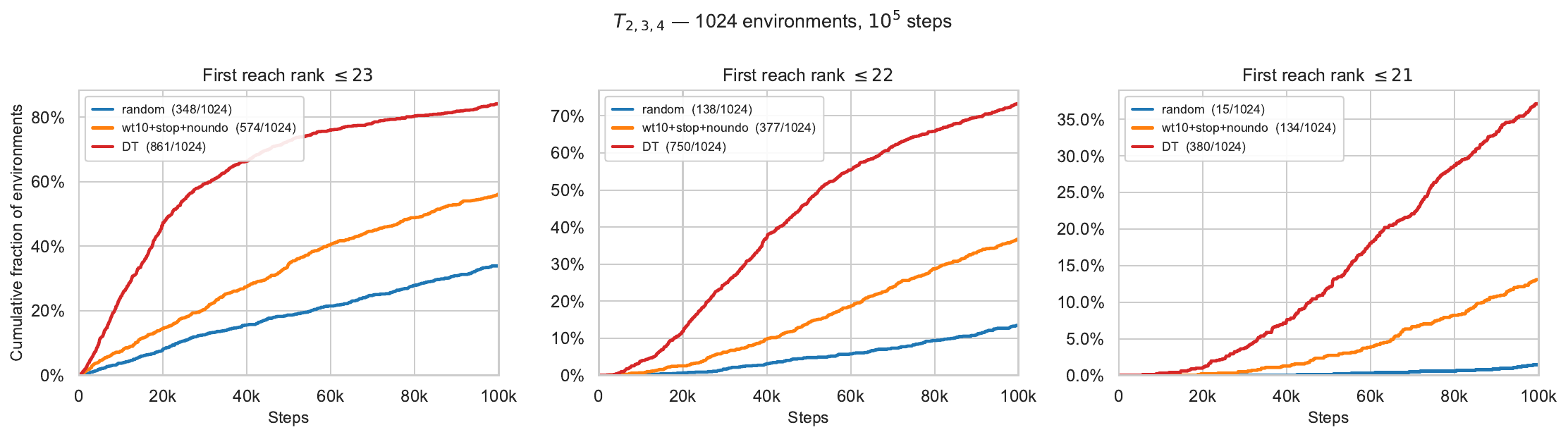}
\includegraphics[width=1.0\linewidth]{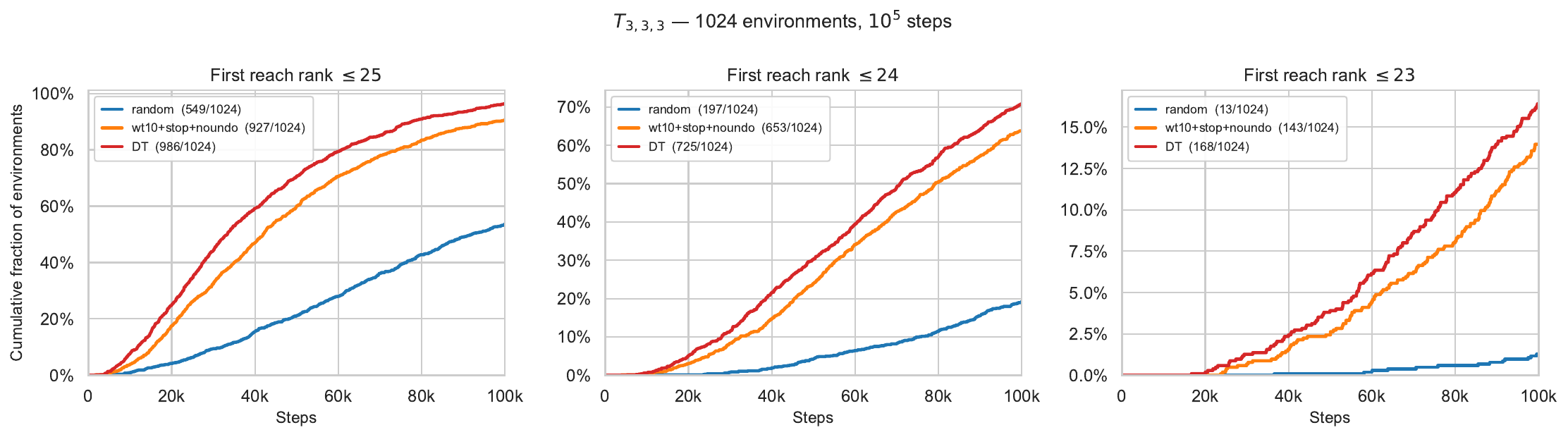}
\caption{Generalization to other formats. Three formats, $T_{2,3,3}$, $T_{2,3,4}$, and $T_{3,3,3}$, are represented, one in each row from the top  to the bottom. The graphs display the performance impact of two settings on flip-graph random walks. They also show the performance advantage of a decision transformer trained on harvested $T_{2,2,2}$ reduction data. See Section \ref{sec:rl_setting}. First $5000$ steps of $T_{2,3,3}$ case is used to select checkpoints and hyperparameters. Steps beyond $5000$ are new.}
\label{fig:all}
\end{figure}

Figure~\ref{fig:all} shows the cumulative fractions of environments reaching certain ranks after certain steps. The figure includes baseline (pure random walk), best non-model setting (see subsection~\ref{sec:non-model}), and the model. This figure uses initial RTG=2, temperature=2, and context length 90. Greedy reduction is not used in the model. 



\subsection{Initial RTG}
The initial returns-to-go (RTG) makes a difference. Higher RTG will encourage the model to try harder. In the training data, the RTG lies in $[0.999^{100}\approx 0.9,1]$. 

\begin{figure}[!htbp]
    \centering
    \includegraphics[height=1.6in]{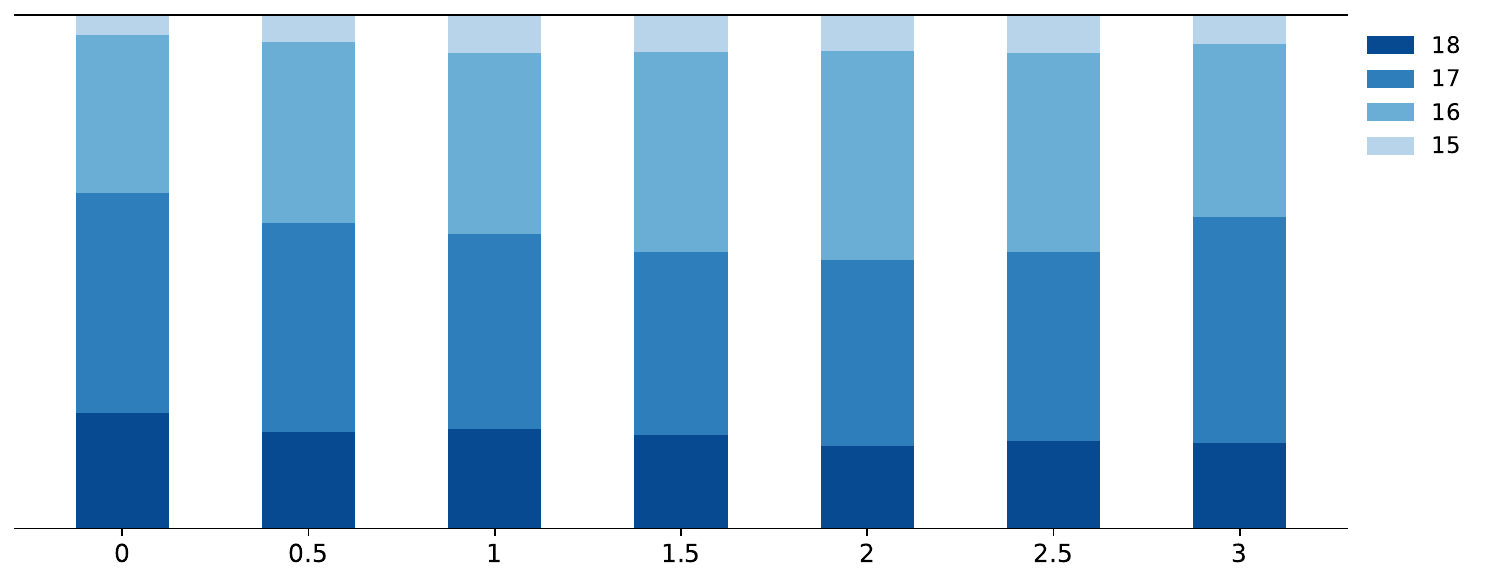}
    \caption{The impact of return-to-go level on the percentage of 1024 environments arriving at lower ranks within 20,000 steps. (Here, the decision transformer is reducing $T_{2,3,3}$ rank from $18$ to $15$.) For specific values, see Table~\ref{tab:rtg}.}
    \label{fig:rtg}
    \vspace{-1cm}
\end{figure}

Figure~\ref{fig:rtg} shows the impact of different inference-time RTG values presented to our trained decision transformer model for each step. We observe that smaller per-step RTG does produce low performance, while slightly higher RTG than training data can improve the performance. However, when RTG is too large, it will effectively fall out of the training data distribution, leading to poorer results. 

\subsection{Context Window Length}
\begin{figure}[!htbp]
    \centering
    \includegraphics[height=1.6in]{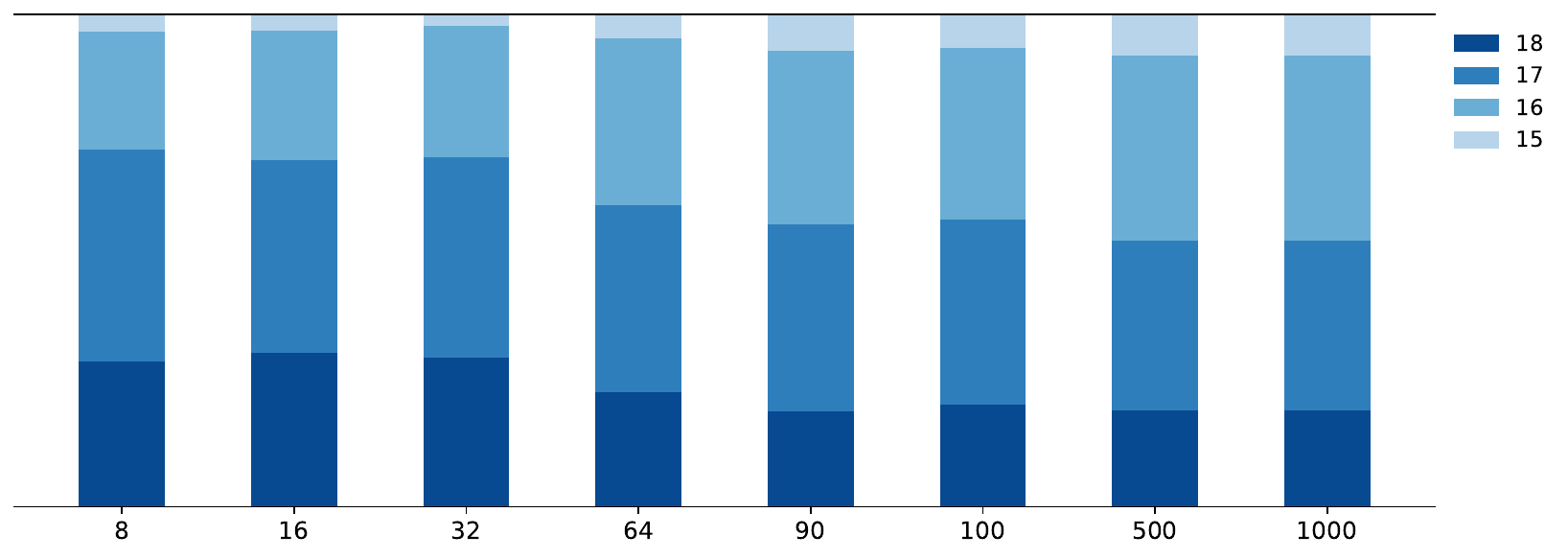}
    \caption{The impact of context length on the percentage of 1024 environments arriving at lower ranks within 20,000 steps. (Here, the decision transformer is reducing $T_{2,3,3}$ rank from $18$ to $15$.) For specific values, see Table~\ref{tab:ctx}.}
    \label{fig:context}
    \vspace{-1cm}
\end{figure}

Figure \ref{fig:context} shows that our model's performance improves as context length increases from $8$ to $100$, demonstrating that the decision transformer is indeed learning longer patterns. Model performance at inference on new format $T_{2,3,3}$ increases as context grows from 8 to 100. It plateaus at around $100$, which is the maximal length of high-quality trajectories we harvested from the flip-graph random walks used to reduce $T_{2,2,2}$.

\subsection{Temperature}
We also investigated the impact of temperature on model performance. The differences are within noise. Overall, temperature $=2.0$ performs slightly better. 
\begin{figure}[!htbp]
    \centering
    \includegraphics[height=1.6in]{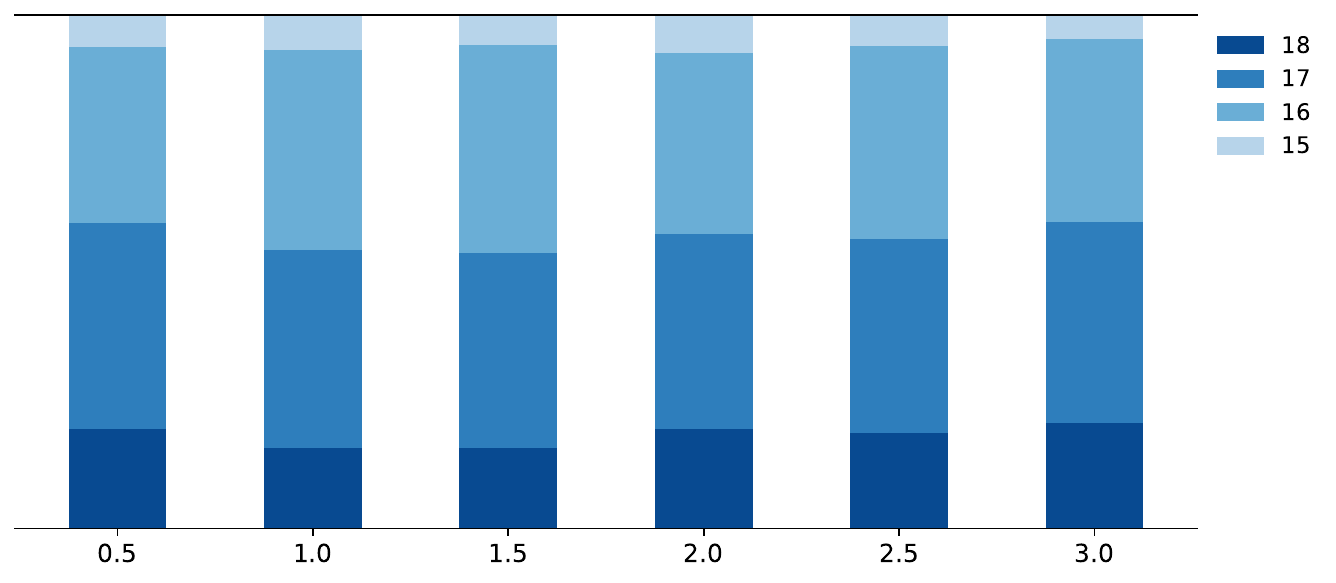}
    \caption{The impact of temperature on the percentage of 1024 environments arriving at lower ranks within 20,000 steps. (Here, the decision transformer is reducing $T_{2,3,3}$ rank from $18$ to $15$.) For specific values, see Table~\ref{tab:temp}.}
    \label{fig:temperature}
    \vspace{-1cm}
\end{figure}

\subsection{Reduce Whenever Possible}
Even though the last actions of trajectories in the training data are reductions whenever they appear, we would like to see whether the model learns to choose them. 

Table~\ref{table:reduction} lists the number of steps between the time when a reduction appears and when it disappears. The number of reductions that disappeared before they were chosen by agents is listed in the ``miss'' row. We conclude that the model does not learn the choice of reductions, and the improvement comes from somewhere else. Misses are common, both in random walk approach and in the decision transformer approach. The new improvement of ``6-action'' in subsection~\ref{sec:6act} now learns it by choosing early and miss less. Nonetheless, the greedy reduction still adds marginal reductions. 
\begin{table}[!htbp]
	\centering
	\begin{tabular}{cccc}
		\hline
		steps until chosen & wt10+noundo &  DT & 6-action \\ \hline
		        1          &     718     & 785 & 1420 \\
		        2          &     104     & 196 & 172 \\
		        3          &     43      & 105 & 68 \\
		       4-5         &     49      & 112 & 62 \\
		       6-10        &     66      &  87 & 42 \\
		      11-20        &     56      &  52 & 13 \\
		      21-50        &     32      &  27 & 0 \\
		      51-100       &      5      &  4  & 0 \\ \hline
		     subtotal      &    1073     & 1367 & 1777 \\ \hline
		       miss        &    1351     & 1948 & 793 \\\hline
	\end{tabular}
	\caption{The exploitation of reduction flips that become available for the case of $T_{2,3,3}$, 20000 steps, 1024 envs. }
    \label{table:reduction}
\end{table}
\begin{figure}
    \centering
    \includegraphics[width=0.3\linewidth]{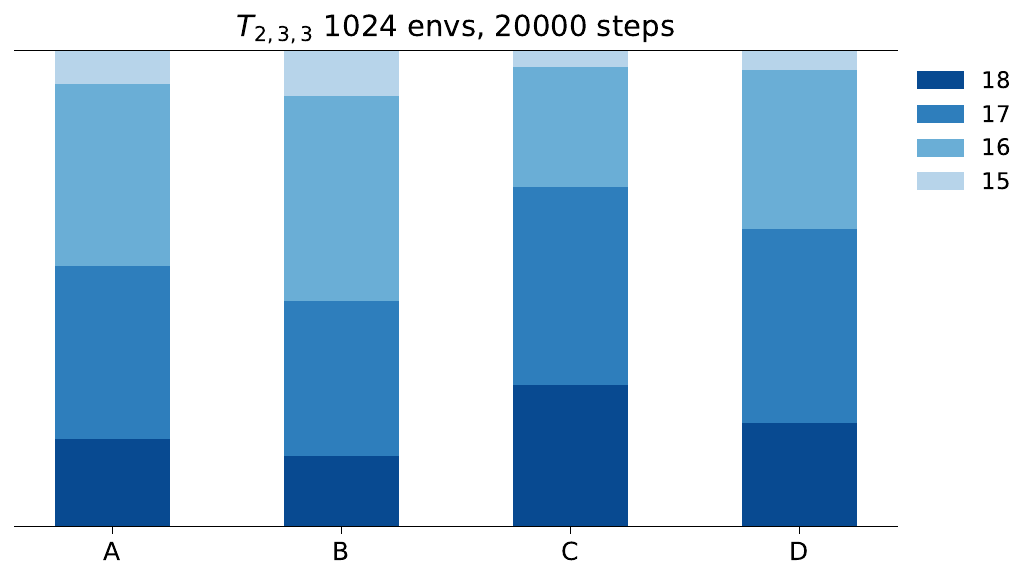}
    \includegraphics[width=0.3\linewidth]{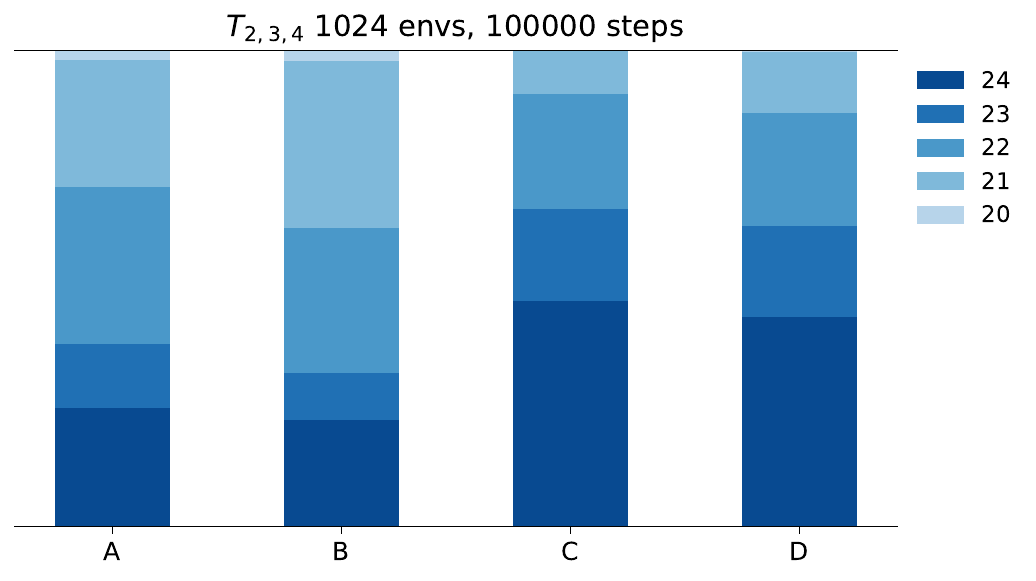}
    \includegraphics[width=0.3\linewidth]{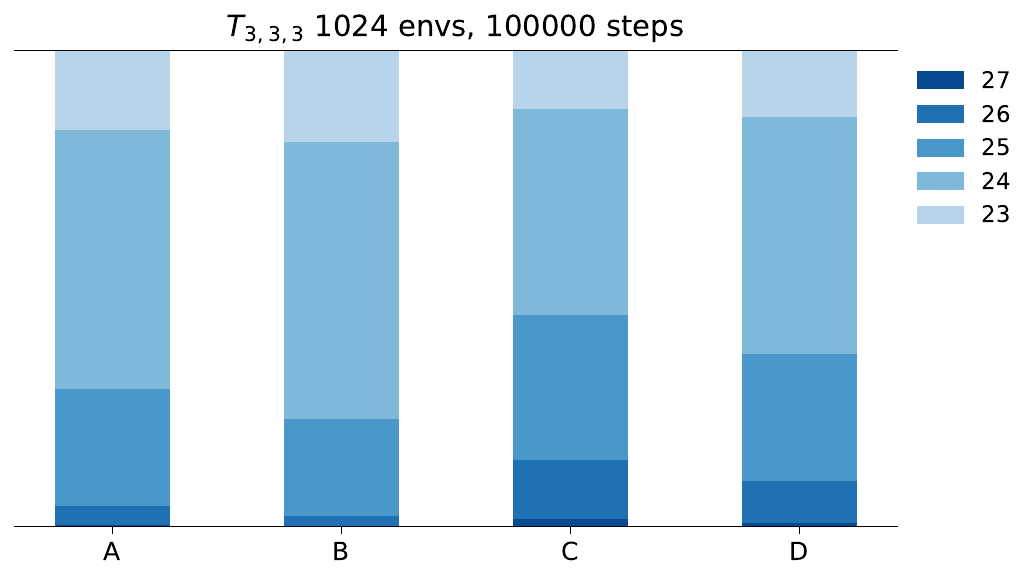}
    \caption{Greedy reduction performance impact: (a) model, (b) model with greedy reduction, (c) random walk with weight and undo mask, (d) same as (c) but with greedy reduction.}
    \label{fig:stop}
    \vspace{-1cm}
\end{figure}
\subsection{Undo Mask}
\begin{figure}[!htbp]
    \centering
    \includegraphics[width=0.3\linewidth]{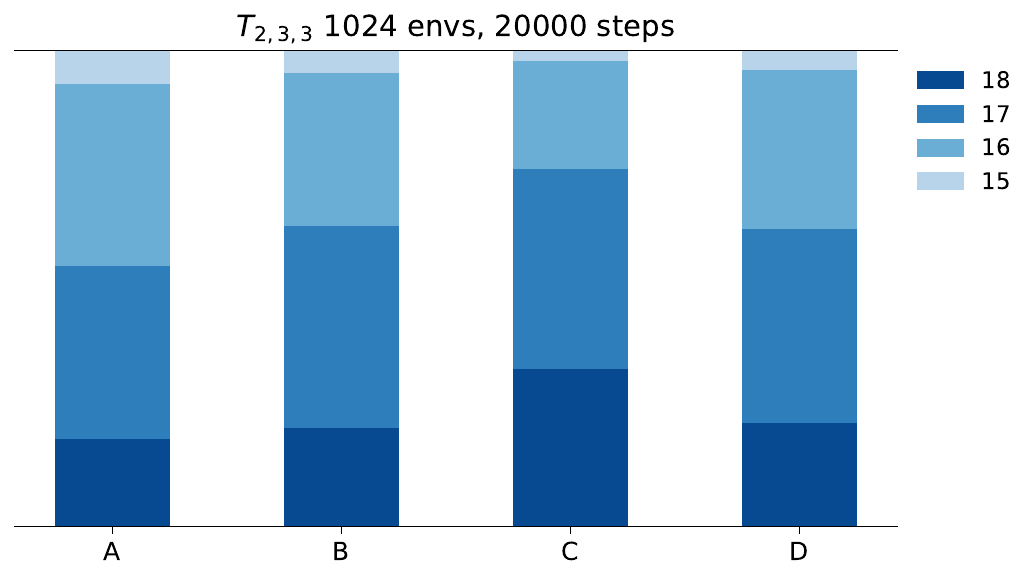}
    \includegraphics[width=0.3\linewidth]{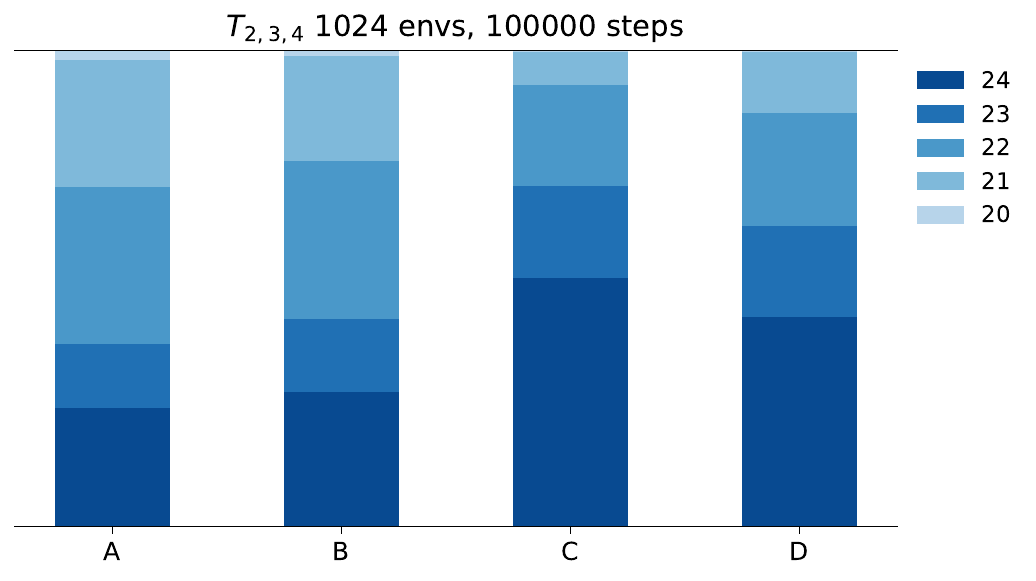}
    \includegraphics[width=0.3\linewidth]{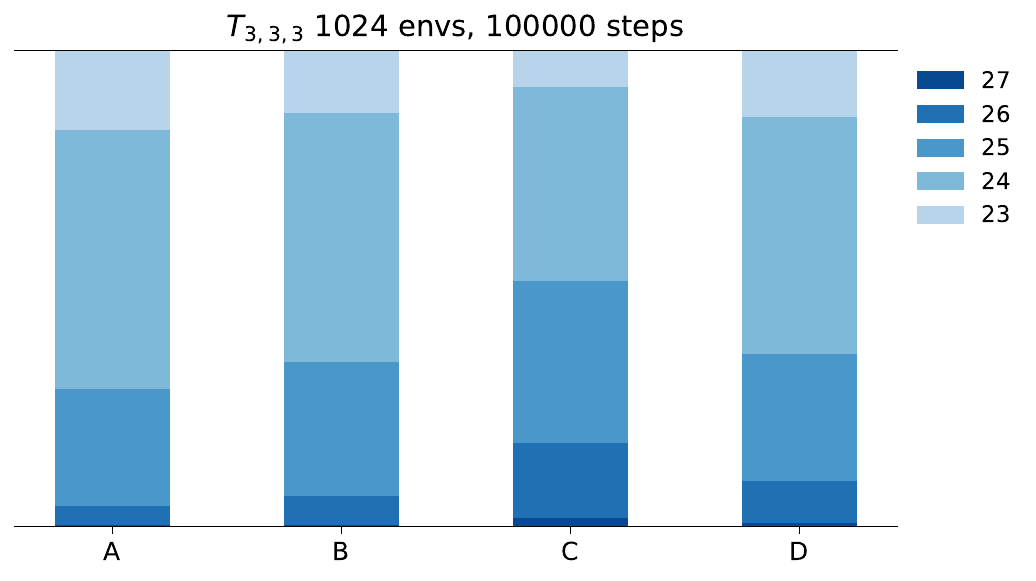}
    \caption{undo mask performance impact: (A) model; (B) model without undo mask; (C) random walk with weight and reduction whenever possible; (D) same as (C) but with undo mask.}
    \label{fig:undo_mask}
    \vspace{-1cm}
\end{figure}

Even though the training data is harvested from random walks  where undo actions are blocked (see Section \ref{sec:offline_experience_date}), the model may still produce these actions due to non-zero property of softmax. Thus, at deployment, the undo actions are always masked, with no additional computational cost. Figure \ref{fig:undo_mask} shows the impact of the undo mask. 
\subsection{Change of Basis} \label{sec:cob}
Recall the tensor $\mathcal{T}$ is a vector in the space $U^*\otimes V^*\otimes W$. Its coefficients depend on the identifications $U\cong \mathbb{F}^{d_U}, V\cong\mathbb{F}^{d_V}$, and $W\cong\mathbb{F}^{d_W}$. In \cite{fawzi2022discovering}, randomly generated bases are used to train the model. We also tried to train another model using these high-diversity data, but did not find a model substantially better than that trained solely on naive $\mnp{2}{2}{2}$ data. 
\subsection{6-Action} \label{sec:6act}
Here we change the number of edge types connecting term nodes to term nodes to 6. Namely, the two different types of actions and the three axes $\{u,v,w\}$ are encoded together. With the same data sources and other parameters unchanged, the new trained model behaves much stronger than 2-action models. Also, because two term nodes connected by different axis edges becomes a reduce, the process of greedy reduction is cheap. 
\begin{table}[!htbp]
    \centering
    \begin{tabular}{c|cccc|ccccc|ccccc}
        \hline
        Terminal Rank & 18&17&16&15&24&23&22&21&20&27&26&25&24&23 \\\hline
        Percentage (\%)&3.6&25.5&57.5&13.4&2.6&3.5&26.5&63.6&3.8&0&1.6&16.0&59.2&23.2\\\hline
        Std dev (\%)&0.6&1.5&1.4&0.6&0.3&0.5&0.5&0.5&0.2&0&0.3&1.0&0.7&0.7\\\hline
        Average Rank & \multicolumn{4}{c|}{$16.19\pm0.01$}&\multicolumn{5}{c|}{$21.37\pm0.02$}&\multicolumn{5}{c}{$23.96\pm0.02$}\\\hline
    \end{tabular}
    \caption{context 90, temperature 2.0, rtg 3.0, greedy reduce, 1024-environment runs for 4 different seeds}
    \label{tab:6act}
    \vspace{-1cm}
\end{table}
\section{Conclusion}
We train a decision transformer model to navigate flip graphs using
\begin{inparaenum}[(i)]
\item
  data harvested from an improved version of flip-graph random walk for the discovery of rank reductions in the classical $T_{2,2,2}$ case,
\item
  an appropriate encoding of term-rewriting state and available flip actions, and 
\item
a return-to-go reward signal devised to encourage exploration.
\end{inparaenum} Our decision transformer reduces multiplication rank in larger matrix formats--generalizing to $T_{2,3,3}$, $T_{2,3,4}$ and $T_{3,3,3}$. Ablation studies show the impact of temperature, context length, greedy reductions, and no-undo mask. 
Our model construction approach provides a recipe to improve, scale, and extend matrix multiplication rank reductions to larger formats.

\subsection{Limitations}
Our model is trained solely on harvested $\mnp{2}{2}{2}$ reduction data, and tested zero-shot on out-of-distribution formats. It might be possible that some online training of other cases such as $\mnp{2}{3}{3}$ could lead to further  improvements when inference moves to even larger formats and higher ranks. It is also worth noting that model performance has significant dependence on  initialization seeds and the number of trained epochs. It is possible that another seed or checkpoint could produce an even better model. 

\subsection{Reproducibility}
Graph dimension is $256$. Number of latent is $2$. GNN has 2 layers. Transformer has dimension $512$, $4$ layers, and $8$ heads. Theta in RoPE is $100$.

\bibliography{bib}

@article{perminov2026meta,
	title={Meta Flip Graph meets Serendipitous Product: new Fast Matrix Multiplication results},
	author={Perminov, Andrew I},
	journal={arXiv preprint arXiv:2606.02480},
	year={2026}
}

@article{fawzi2022discovering,
	title={Discovering faster matrix multiplication algorithms with reinforcement learning},
	author={Fawzi, Alhussein and Balog, Matej and Huang, Aja and Hubert, Thomas and Romera-Paredes, Bernardino and Barekatain, Mohammadamin and Novikov, Alexander and R. Ruiz, Francisco J and Schrittwieser, Julian and Swirszcz, Grzegorz and others},
	journal={Nature},
	volume={610},
	number={7930},
	pages={47--53},
	year={2022},
	publisher={Nature Publishing Group UK London}
}

@article{strassen1969,
  title={Gaussian elimination is not optimal},
  author={Strassen, Volker},
  journal={Numerische Mathematik},
  volume={13},
  number={4},
  pages={354--356},
  year={1969},
  publisher={Springer}
}

@article{strassen1987,
  title = {Relative bilinear complexity and matrix multiplication},
  author = {Volker Strassen},
  journal = {Journal für die reine und angewandte Mathematik},
  volume = {375-376},
  pages = {406--443},
  year = {1987},
  doi = {10.1515/crll.1987.375-376.406},
  url = {https://doi.org/10.1515/crll.1987.375-376.406}
}

@inproceedings{coppersmith1987matrix,
  title={Matrix multiplication via arithmetic progressions},
  author={Coppersmith, Don and Winograd, Shmuel},
  booktitle={Proceedings of the Nineteenth Annual ACM Symposium on Theory of Computing},
  pages={1--6},
  year={1987},
  organization={ACM}
}

@inproceedings{williams2012,
author = {Williams, Virginia Vassilevska},
title = {Multiplying matrices faster than coppersmith-winograd},
year = {2012},
isbn = {9781450312455},
publisher = {Association for Computing Machinery},
address = {New York, NY, USA},
url = {https://doi.org/10.1145/2213977.2214056},
doi = {10.1145/2213977.2214056},
booktitle = {Proceedings of the Forty-Fourth Annual ACM Symposium on Theory of Computing},
pages = {887–898},
numpages = {12},
location = {New York, New York, USA},
series = {STOC '12}
}

@article{schwartz2025towards,
  title={Towards Faster Feasible Matrix Multiplication by Trilinear Aggregation},
  author={Schwartz, Oded and Zwecher, Eyal},
  journal={arXiv preprint arXiv:2508.01748},
  year={2025}
}

@misc{khoruzhii2026lita,
  author       = {Kirill Khoruzhii and Patrick Gel{\ss} and Sebastian Pokutta},
  title        = {Local Improvements to Trilinear Aggregation},
  year         = {2026},
  url          = {https://github.com/khoruzhii/lita}
}

@article{dumas2025non,
  title={A non-commutative algorithm for multiplying 4x4 matrices using 48 non-complex multiplications},
  author={Dumas, Jean-Guillaume and Pernet, Cl{\'e}ment and Sedoglavic, Alexandre},
  journal={arXiv preprint arXiv:2506.13242},
  year={2025}
}

@inproceedings{williams2024new,
  title={New Bounds for Matrix Multiplication: from {A}lpha to {O}mega},
  author={Vassilevska Williams, Virginia and Xu, Yinzhan and Xu, Zixuan and Zhou, Renfei},
  booktitle={Proceedings of the 2024 Annual ACM-SIAM Symposium on Discrete Algorithms (SODA)},
  pages={3792--3835},
  year={2024},
  organization={Society for Industrial and Applied Mathematics},
  doi={10.1137/1.9781611977912.134},
  url={https://epubs.siam.org/doi/10.1137/1.9781611977912.134}
}

@article{novikov2025alphaevolve,
	title={Alphaevolve: A coding agent for scientific and algorithmic discovery},
	author={Novikov, Alexander and V{\~u}, Ng{\^a}n and Eisenberger, Marvin and Dupont, Emilien and Huang, Po-Sen and Wagner, Adam Zsolt and Shirobokov, Sergey and Kozlovskii, Borislav and Ruiz, Francisco JR and Mehrabian, Abbas and others},
	journal={arXiv preprint arXiv:2506.13131},
	year={2025}
}

@inproceedings{kauers2023flip,
	title={Flip graphs for matrix multiplication},
	author={Kauers, Manuel and Moosbauer, Jakob},
	booktitle={Proceedings of the 2023 International Symposium on Symbolic and Algebraic Computation},
	pages={381--388},
	year={2023}
}

@article{perminov2026fast,
	title={Fast Matrix Multiplication in Small Formats: Discovering New Schemes with an Open-Source Flip Graph Framework},
	author={Perminov, Andrew I},
	journal={arXiv preprint arXiv:2603.02398},
	year={2026}
}

@article{kauers2025exploring,
	title={Exploring the Meta Flip Graph for Matrix Multiplication},
	author={Kauers, Manuel and Wood, Isaac},
	journal={arXiv preprint arXiv:2510.19787},
	year={2025}
}

@article{chen2021decision,
	title={Decision transformer: Reinforcement learning via sequence modeling},
	author={Chen, Lili and Lu, Kevin and Rajeswaran, Aravind and Lee, Kimin and Grover, Aditya and Laskin, Misha and Abbeel, Pieter and Srinivas, Aravind and Mordatch, Igor},
	journal={Advances in neural information processing systems},
	volume={34},
	pages={15084--15097},
	year={2021}
}

@inproceedings{schlichtkrull2018modeling,
	title={Modeling relational data with graph convolutional networks},
	author={Schlichtkrull, Michael and Kipf, Thomas N and Bloem, Peter and Van Den Berg, Rianne and Titov, Ivan and Welling, Max},
	booktitle={European semantic web conference},
	pages={593--607},
	year={2018},
	organization={Springer}
}

@inproceedings{arai2024adaptive,
  title={Adaptive flip graph algorithm for matrix multiplication},
  author={Arai, Yamato and Ichikawa, Yuma and Hukushima, Koji},
  booktitle={Proceedings of the 2024 International Symposium on Symbolic and Algebraic Computation},
  pages={292--298},
  year={2024}
}

@inproceedings{moosbauer2025flip,
  title={Flip graphs with symmetry and new matrix multiplication schemes},
  author={Moosbauer, Jakob and Poole, Michael},
  booktitle={Proceedings of the 2025 International Symposium on Symbolic and Algebraic Computation},
  pages={233--239},
  year={2025}
}

@article{jaegle2022perceiver,
  title={Perceiver io: A general architecture for structured inputs \& outputs},
  author={Jaegle, Andrew and Borgeaud, Sebastian and Alayrac, Jean-Baptiste and Doersch, Carl and Ionescu, Catalin and Ding, David and Koppula, Skanda and Zoran, Daniel and Brock, Andrew and Shelhamer, Evan and others},
  journal={arXiv preprint arXiv:2107.14795},
  year={2021}
}

\pagebreak
\appendix

\section{Results for other formats}\label{app:results_for_other_formats}
\begin{table}[!htbp]
    \centering
    \begin{tabular}{cccccccc}
    \hline
      Terminal Rank   & 0&0.5&1.0&1.5&2.0&2.5&3 \\ \hline
       18  & 231&193&198&186&164&174&171\\
       17&437&416&389&365&372&377&450\\
       16&316&362&362&400&416&398&346\\
       15&40&53&75&73&72&75&57 \\ \hline
    \end{tabular}
    \caption{RTG}
    \label{tab:rtg}
\end{table}
\begin{table}[!htbp]
    \centering
    \begin{tabular}{cccccccccc}
    \hline
      Terminal Rank   & 8&16&32&64&90&100&200&500&1000 \\ \hline
       18  & 302&320&310&239&198&212&186&200&200\\
       17&441&401&417&389&389&386&380&354&354\\
       16&245&269&273&346&362&357&400&385&385\\
       15&36&34&24&50&75&69&58&85&85\\ \hline
    \end{tabular}
    \caption{Context Length}
    \label{tab:ctx}
\end{table}
\begin{table}[!htbp]
    \centering
    \begin{tabular}{ccccccc}
    \hline
      Terminal Rank   & 0.5&1.0&1.5&2.0&2.5&3 \\ \hline
       18  & 199&161&161&198&190&210\\
       17&410&395&389&389&387&401\\
       16&351&399&415&362&386&366\\
       15&64&69&59&75&61&47\\ \hline
    \end{tabular}
    \caption{Temperature}
    \label{tab:temp}
\end{table}
\begin{table}[!htbp]
    \centering
    \begin{tabular}{c|cccc|ccccc|ccccc}
    \hline
Terminal Rank & 18 & 17 & 16 & 15 &24 &23 &22 &21 &20 &27&26&25&24&23\\ \hline
A & 188 & 373 & 390 & 73 &254 &138 &338 &273 &21 &3&41&252&557&171\\
B & 152&332&441&99 &228&103&310&361&22 &1&22&208&595&198\\
C & 304&426&258&36 &485&198&248&92&1 &17&125&312&445&125\\
D & 222 & 417 & 343 & 42 &450 &197 &243 &130 &4 &8&89&274&510&143\\ \hline
    \end{tabular}
    \caption{Greedy}
    \label{tab:greedy}
\end{table}
\begin{table}[!htbp]
    \centering
    \begin{tabular}{c|cccc|ccccc|ccccc}
    \hline
Terminal Rank & 18 & 17 & 16 & 15 &24 &23 &22 &21 &20 &27&26&25&24&23\\ \hline
A & 188 & 373 & 390 & 73 &254 &138 &338 &273 &21 &3&41&252&557&171\\
B & 211 & 436 & 329 & 48 &290 &156 &341 &225 &12 &3&62&289&535&135\\
C & 339 & 429 & 233 & 23 &535 &198 &216 &71 &4 &19&161&347&418&79\\
D & 222 & 417 & 343 & 42 &450 &197 &243 &130 &4 &8&89&274&510&143\\ \hline
    \end{tabular}
    \caption{Undo}
    \label{tab:undo}
\end{table}




\end{document}